\pdfoutput=1
\documentclass[10pt,twocolumn,letterpaper]{article}

\usepackage{cvpr}             

\usepackage{amsmath,amssymb}
\usepackage{booktabs}
\usepackage{multirow}
\usepackage{graphicx}
\usepackage{xcolor}
\usepackage{microtype}

\newcommand{\vla}{\pi_{\mathrm{VLA}}}
\newcommand{\vlm}{\pi_{\mathrm{VLM}}}

\newcommand{\ot}{o_t}

\definecolor{cvprblue}{rgb}{0.21,0.49,0.74}
\usepackage[pagebackref,breaklinks,colorlinks,allcolors=cvprblue]{hyperref}
\hypersetup{
  pdftitle={REUSE: REgrasping for USE in Task-Conditioned In-Hand Manipulation},
  pdfauthor={Wolin Liang, Yirui Yuan, Chenxu Zhang, Zhoutou Liu, Yang Gao, Zhanpeng Jin}
}

\def\confName{CVPR}
\def\confYear{2027}

\title{REUSE: REgrasping for USE in Task-Conditioned\\In-Hand Manipulation}

\author{%
Wolin Liang$^{1}$ \quad Yirui Yuan$^{1}$ \quad Chenxu Zhang$^{1}$\\
Zhoutou Liu$^{1}$ \quad Yang Gao$^{1}$ \quad Zhanpeng Jin$^{1}$\\
$^{1}$School of Future Technology, South China University of Technology, Guangzhou, China\\
\texttt{202610196903@mail.scut.edu.cn}, \texttt{gaoyang2025@scut.edu.cn}, \texttt{zjin@scut.edu.cn}
}

\begin{document}
\maketitle

\begin{figure*}[t]
  \centering
  \includegraphics[width=\textwidth]{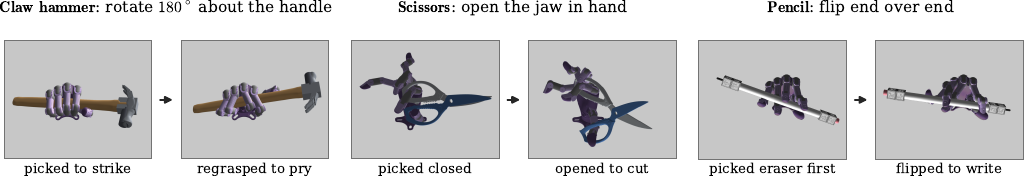}
  \caption{\textbf{Pick is not use.} The grasp that picks a tool is often not
  the grasp that uses it. A claw hammer picked for striking must be rotated by
  $180^\circ$ about its handle to pry; scissors that are closed after the pick
  must be opened in hand before cutting; a pencil picked eraser-end first must
  be flipped end-over-end before writing. Each pair shows simulator frames
  before and after the in-hand regrasp, from one camera fixed to the wrist.
  The benchmark asks a policy to decide, from two camera views, whether the
  current grasp suits the instructed task, and to change it in hand when it
  does not.}
  \label{fig:teaser}
\end{figure*}

\begin{abstract}
A dexterous hand can change how it holds a tool after picking it up, and tool
use often requires it: a claw hammer picked for striking must be rotated in
the hand before it can pry, closed scissors must be opened before cutting, and
a pencil held eraser-end forward must be flipped before writing. Task-oriented
grasping chooses a grasp once, before the pick; in-hand reorientation is given
its goal. Neither judges whether the grasp \emph{already in the hand} fits the
instructed use. We study \emph{task-conditioned in-hand regrasping}: given the
use and the current grasp, judge whether the grasp affords the use, and if
not, change it in hand. We present REUSE (REgrasping for USE) and a simulated
benchmark with three tools. A vision-language model (VLM), fine-tuned on
grasp states labeled by simulator predicates, makes the judgment from a
third-person and a wrist view; reinforcement-learning teachers, chained
backward from the final use, pick, regrasp, and use the tools; and the
regrasp is distilled into a vision-language-action (VLA) policy. We test the
step by the use that follows it. From grasps that a teacher delivers, using
the tool directly succeeds from 50.2\% of the hammer and 46.7\% of the pencil
starts, and always regrasping from 50.0\% and 44.3\%; judging first raises
this to 99.7\% and 89.7\%, within 1.3 points of an oracle decision. The
hammer is always delivered in the strike grasp, so the instruction alone
decides; the pencil grasp must be read from the images, and without the
wrist view the pencil falls to 42.8\%. When the VLA takes the step by itself, the use succeeds from 97.0\%
and 75.9\%. For scissors, whose
regrasp is harmless when it is not needed, always opening the jaw is best
(98.9\% against 94.3\% without the step). A general-purpose multimodal model
answers 28.9\% of the planner's test questions, the planner 77.1\%.
\end{abstract}

\section{Introduction}
\label{sec:intro}

A parallel gripper can pick up a hammer, but it cannot turn the hammer around
in its fingers. A dexterous hand can, and tool use often depends on it,
because the grasp that picks a tool is often not the grasp that uses it.
Consider pulling a nail. The robot takes a claw hammer from a rack in the
grasp it would use to strike. To pry, it must rotate the hammer by $180^\circ$
about its handle, with the fingers alone, until the claw points forward.
Scissors that are closed after the pick must likewise be opened before they
can cut, and a pencil picked eraser-end first must be flipped end-over-end
before it can write. In each case the policy must notice that the current
grasp does not fit the instructed task, change it \emph{in hand}, and then use
the tool. If the same hammer is to drive the nail instead, the policy must
leave the grasp alone.

Current policies cover parts of this loop. Vision-language-action (VLA)
policies~\cite{rt2,openvla,pi0,pi05} learn from teleoperated demonstrations,
in which in-hand regrasps are hard to produce, and they remain limited on
contact-rich dexterous skills~\cite{unitacvla}. Reinforcement learning (RL)
in simulation produces the finger motion, but with the target given: in-hand
reorientation policies are commanded a goal pose or a
motion~\cite{dactyl,chen2023visual,poise,tacbpm}, and a recent tool policy
tracks a goal-pose sequence taken from a human video~\cite{simtoolreal}. Such
a sequence is fixed in advance and tells when a pose is reached, not whether
the task is done. Hierarchical systems select subtasks
with a language model~\cite{saycan,innermonologue,shi2025hirobot} or chain
separately trained skills~\cite{chen2023sequential}, but do not ask whether
the grasp at hand suits the next step. What is missing is a loop that decides
from the task and the object state \emph{whether} a regrasp is needed, and
then carries it out.

Our key idea is to separate this decision from its execution, and to test
both by what they are for: the use that follows. We propose REUSE (REgrasping
for USE), which has three parts. A vision-language model (VLM) planner looks
at the hand from a third-person view and a wrist view and judges whether the
grasp in the hand affords the instructed use; it never outputs actions.
Reinforcement-learning teachers pick the tool, regrasp it, and use it. The
teachers of a tool are chained backward from the final use, so a handover is
rewarded only when the later stages can use it. Finally, the in-hand regrasp
is distilled into a VLA that judges the grasp from images and touch and then
moves the fingers.

We instantiate REUSE in simulation with a 20-DoF hand on a claw hammer, a
pair of scissors, and a pencil (Fig.~\ref{fig:teaser}). The experiment that
defines the paper is simple. A teacher brings the tool into the hand; the
instruction names the use; and we compare the success of that use with and
without the step that judges the grasp and regrasps when needed. The model is
asked for this one step, not for the whole task. Our contributions are:
\begin{enumerate}
\item \textbf{A benchmark for task-conditioned in-hand regrasping}: three
  tools, three kinds of regrasp (a rotation about the handle, the opening of
  an articulated tool, an end-over-end flip), states in which the correct
  decision is to keep the grasp, and functional success criteria.
\item \textbf{A grasp-conditioned judgment.} A VLM that states the grasp in
  the hand and whether it affords the use. From teacher-delivered grasps it
  raises the success of the use from 50.2\% to 99.7\% (hammer) and from
  46.7\% to 89.7\% (pencil), at most 1.3 points below an oracle decision; for
  the pencil, a wrist view accounts for most of this.
\item \textbf{Backward-chained teachers} that pick, regrasp, and use the
  tools: the scissors chain finishes from 87.7\% of held-out starts and the
  two hammer chains from 97.7\% and 99.0\%.
\item \textbf{A VLA that executes the regrasp.} Distilled from the regrasp
  experts, it reaches 76.5\% on the pencil against 81.5\% for its expert and
  94.2\% on the hammer. Taking the whole step from teacher-delivered grasps,
  it raises the use to 97.0\% (hammer) and 75.9\% (pencil); its remaining
  loss is in the actions, not in the judgment.
\end{enumerate}

\section{Related Work}
\label{sec:related}

\paragraph{Task-oriented grasping and in-hand regrasping.}
Grasp taxonomies describe how humans hold tools for different
purposes~\cite{cutkosky1989,feix2016}. Task-oriented grasping selects a grasp
by what it affords for the task, beyond
stability~\cite{dang2012semantic,murali2020taskgrasp}, and functional
grasping extends this to dexterous hands~\cite{huang2025fungrasp}. These
methods choose a grasp once, at pick time. We keep the idea of task-conditioned
suitability but apply it to a grasp that is already formed: the policy decides
whether to keep or change it and then executes the change.

Learning-based in-hand manipulation reorients objects to a commanded pose or
along a commanded
motion~\cite{dactyl,chen2023visual,dexgen,poise,tacbpm}, and contact-state
primitives or online model estimation handle in-hand tool
motions~\cite{apricot,stewart2026}. In our setting the target grasp follows
from the task and the object state, and the correct action may be to do
nothing, a case that a reorientation policy is not asked to solve.

Tool-use systems are closest to ours. Mana learns articulated-tool
manipulation~\cite{mana}; retargeting-guided and hierarchical RL learn
multifingered tool skills~\cite{regrind,hier_tool}; DexTaG adds tactile
guidance~\cite{dextag}. SimToolReal trains one object-centric RL policy that
grasps a tool, rotates it in hand, and uses it by tracking goal poses
extracted from a human video, and transfers it to hardware
zero-shot~\cite{simtoolreal}. Its authors note that tracking poses does not
guarantee functional completion, that the tool is assumed rigid, and that the
goal sequence is not replanned. In contrast, REUSE decides from the
instruction and the observed object state which regrasp, if any, is needed,
scores tasks by their functional outcome, and includes an articulated tool. It
does not yet match SimToolReal's range of tools or its real-robot
evaluation.

\paragraph{VLA models and hierarchical planning.}
VLA models map images and instructions to
actions~\cite{rt2,openvla,pi0,pi05}; tactile VLAs add
touch~\cite{yuan2026ftp1,unitacvla,touchworld}, and post-training adapts VLAs
to high-DoF hands~\cite{wuji2026}. Diffusion Policy and ACT are imitation
policies without language~\cite{diffusion_policy,act}. Most of this
supervision is human demonstration; our VLA is supervised by RL teachers.
Hierarchical systems split the problem. SayCan and Inner Monologue ground
language plans in a library of
skills~\cite{saycan,innermonologue}; hierarchical VLAs predict a language
subtask and then actions, with one model or
two~\cite{pi05,shi2025hirobot,nvidia2025gr00tn1}. REUSE has this two-level
form. It differs in what the high level is asked---whether the current grasp
suits the task, tested on counterfactual pairs---and in where the low level's
supervision comes from.

\paragraph{Skill chaining and distillation.}
Long-horizon dexterous tasks are often solved by chaining sub-policies.
Reverse curricula start RL near the goal~\cite{florensa2017reverse};
terminal-state regularization keeps a skill's end states inside the next
skill's start set~\cite{lee2021adversarial}; Sequential Dexterity trains
sub-policies forward, fine-tunes them backward with a learned
transition-feasibility function, and reuses that function to select the stage
at run time~\cite{chen2023sequential}. Our teachers follow the same backward
idea with two differences: the feasibility signal is the actual success of
the frozen downstream stages, not a learned estimate, and the handover time
can be an output of the policy. Stage selection moves to a VLM that sees
images, so that it survives the distillation into a student without
privileged state.
Distilling privileged RL teachers into sensor-based students is standard in
dexterous sim-to-real~\cite{chen2019learning,chen2023visual}, and DAgger and
noise injection correct the student's state
distribution~\cite{dagger,laskey2017dart}. We distill the regrasp experts
into a VLA and measure where the student loses success. We feed five fingertip pads to the VLA and claim no new tactile
representation.

\section{Problem and Benchmark}
\label{sec:problem}

\subsection{Task-Conditioned In-Hand Regrasping}
A task is an instruction $l$ and an initial object state $\phi$. Instructions
are either explicit (drive the nail; pull the nail; cut the rope; write a
line; erase the line) or conditional on what the robot sees (drive the nail if
it stands proud, pull it if it is driven in; write then erase if the board is
blank, erase then write if it has a line). The object state $\phi$ holds what
such instructions depend on: the nail, the scissors jaw, the board, and which
end of the pencil is forward. The robot observes
$\ot=(I^{3p}_t,I^{w}_t,q_t,\tau_t)$: a third-person image, a wrist image,
finger joints and wrist pose, and fingertip tactile readings. A motor command
$a_t$ has 26 dimensions at 50~Hz: a 6-DoF wrist increment and increments of
the 20 finger-joint targets.

We decompose the policy into a discrete planner and a continuous executor:
\begin{equation}
  z_t = \vlm(I^{3p}_t,I^{w}_t,l,h_t), \quad
  a_{t:t+H-1} = \vla(\ot,l,z_t),
  \label{eq:decomp}
\end{equation}
where $z_t\in\mathcal{Z}$ is the active subtask, $h_t$ is the list of subtasks
completed so far, and $H=32$ is the chunk length. The planner sees images
only and outputs no actions; it is queried at decision ticks, and $z_t$ is
held in between.

A task succeeds when its functional predicate holds: the nail is driven at
least 16~mm and stays there for 10 ticks; a driven nail is pulled back to
within 2~mm of its undriven height; the rope is severed; an ink trace reaches
3~cm from its first point; 80\% of the line is erased.

\paragraph{Keep or change.} Every tool has states in which the grasp already
fits the next action, and the correct subtask is then the use itself: a
hammer in the strike grasp when the nail stands proud, scissors whose jaw is
already open, a pencil whose needed end is already forward. A planner that
always asks for a regrasp is wrong in these states. We test the decision with
\emph{counterfactual pairs}: two questions that share the scene and differ in
one object-state variable, or share the image and differ in the instruction,
and whose correct subtasks differ. A pair counts only if both answers are
right, so a planner that ignores the varied factor scores zero.

\subsection{Tools and Subtasks}
\paragraph{Claw hammer.} The hammer rests on a rack beside a board with a
nail. The pick delivers the strike grasp. Driving the nail is
pick$\to$align$\to$strike. Pulling a driven nail is pick$\to$regrasp$\to$pry,
where the regrasp rotates the hammer by $180^\circ$ about its handle to bring
the claw forward. The nail is a scripted joint: impacts advance it by the work
they deliver, and the claw drags it back out.

\paragraph{Scissors.} Closed scissors stand in a holder, and a rope of 24
linked segments is strung between two posts. The task is pick (reach, pass the
fingers through the rings, lift out), open the jaw if it is closed, align the
open jaw with the rope, and cut; a cut removes the link between two segments.

\paragraph{Pencil.} A pencil stands in a holder (inner diameter 3.4~cm) with
its tip or its eraser up, beside a whiteboard that is blank or carries a
line. Writing needs the tip forward and erasing the eraser, so a held pencil
must be flipped end over end when the wrong end is forward. The pencil is
the hardest tool to pick, because the pick must form a fingertip grasp
inside a narrow holder.

\subsection{Evaluation Protocol}
\label{sec:protocol}
The main measurement is the success of a use from a delivered grasp: a
teacher brings the tool into the hand, the instruction names the use, and a
method either hands the state to the teacher of the use or first runs the
regrasp. We compare using the tool directly, always regrasping, regrasping
when the planner says so, and an oracle decision. The planner alone is
scored by next-subtask and counterfactual-pair accuracy, the VLA by the
success of the regrasp (the grasp that the instruction requires, held for
0.5~s), and the teacher chains by full-task success.

Checkpoints are selected without test data. Test starts are held out by
group: hand-start seeds for the hammer, grasp-library entries for the pencil,
and generation-seed groups of simulated teleoperation episodes for the
scissors. The scissors split is the weakest, because the recordings behind
its test groups also contribute other variants to training; we therefore also
report a family of episodes from a recording that training never saw. Where a
planner is evaluated on teacher starts, we keep only starts whose source is
not in the planner's training data. We give counts for the main success
rates and Wilson 95\% intervals in the supplement.

\section{Method}
\label{sec:method}

\begin{figure*}[t]
  \centering
  \includegraphics[width=17.42cm]{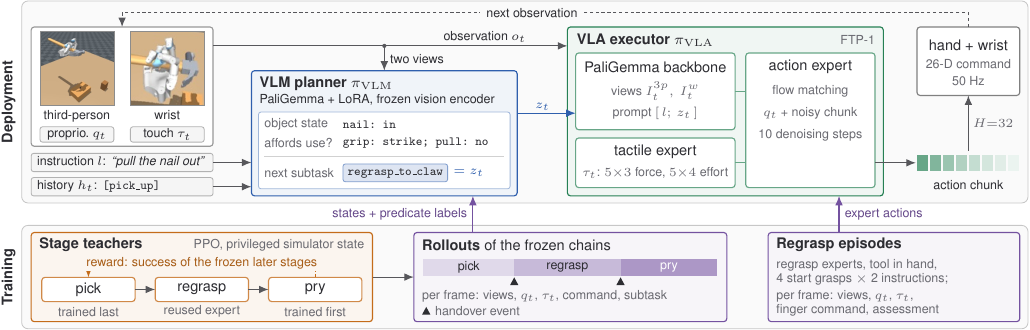}
  \caption{\textbf{REUSE framework}, shown for pulling a driven nail.
  \emph{Deployment:} the VLM planner states the object state and whether the
  current grasp affords the next use, then names the subtask $z_t$ (a regrasp
  here, as the hammer is held for striking); the VLA executes the regrasp.
  \emph{Training:} stage teachers are chained in reverse order; states of
  their rollouts supervise the planner, and episodes of the regrasp experts
  supervise the VLA. Either model can take the judgment in the experiments.}
  \label{fig:method}
\end{figure*}

\subsection{VLM Planner}
\label{sec:planner}
\paragraph{Model and answer format.} The planner
(Fig.~\ref{fig:method}) is the
PaliGemma~\cite{beyer2024paligemma} backbone of our VLA with a rank-16 LoRA
adapter~\cite{hu2022lora}; the vision encoder is frozen. It receives two
$224\times224$ images (third-person and wrist), the instruction, and the list
of subtasks completed so far. It answers in one line: the object-state keys,
whether the current grasp affords the function that comes next, and the next
subtask, for example ``\texttt{nail:~in; grip:~strike; pull:~no.
next:~regrasp\_to\_claw}''. The next subtask is a deterministic function of
the instruction, the history, and the state keys, so the planner has to read
the state to choose the subtask. Answers are decoded greedily and parsed. The
vocabulary has six or seven subtasks per tool and is coarser than the teacher
stages in places; its \emph{strike}, for instance, covers the teachers' align
and strike.

\paragraph{Training data.} The grasp labels come from the simulator and need
no annotation: a state is rendered, and predicates on the tool pose in the
palm frame and on the fingertip contacts name the grasp (for the hammer:
face or claw within $25^\circ$ of the work direction, grip 4.5 to 12~cm from
the head, three finger groups in contact). The training set has 32,212 such
next-subtask questions over 19,498 two-view image pairs, roughly balanced
over tool and subtask, mixed with about 97,000 pointing and affordance
questions (a public affordance set and projected functional parts of our
tools) that preserve the spatial skills of the backbone. Counterfactual pairs
render the same scene with a different grasp or object state. Validation and
test states are held out by grasp-library entry, layout seed, or source
episode.

\paragraph{Teacher-delivered states.} The states above are library grasps.
For the experiment of Sec.~\ref{sec:exp-main} the planner is trained further
on states that the teachers deliver from other starts, and when the
instruction names the use it answers with the grasp only, for example
``\texttt{grip:~strike; pull:~no. next:~regrasp\_to\_claw}'', so that the
decision does not depend on reading the nail. The planner answers single
frames; all accuracies are measured with the true history in the prompt.

\subsection{Stage Teachers}
\label{sec:teachers}
Each stage teacher is a PPO policy~\cite{ppo} at 50~Hz that reads privileged
simulator state (hand, tool, target, and contact forces) and outputs
increments of the 26-D command. The supplement lists every stage.

\paragraph{Backward chaining.} A chain is built from its end. The final stage
(cut, strike, or pry) is trained first, on a pool of start states. It is then
frozen, and the stage before it is trained with a terminal reward of $+50$ if
the frozen stages after it finish the task and $-20$ if the tool is dropped.
This repeats toward the pick. A handover is thus rewarded only when the later
stages can use it, and no one has to write down what a good handover state
is. Rewards are in the supplement.

\paragraph{Handover.} Stages that end with a decision carry a 27th action
dimension, a handover logit, and end when it is positive for three
consecutive ticks. Two handovers are also gated by a predicate that is not
part of the reward: the hammer pick may hand over only in a strike grasp, and
the scissors open stage only once the jaw is open.

\paragraph{Start states and reused experts.} Start-state pools come from
simulated teleoperation episodes (scissors) or scripted controllers (hammer
and pencil), ordered as a reverse curriculum~\cite{florensa2017reverse}; no
recorded action is imitated. The pencil flip and the hammer regrasp are
goal-conditioned in-hand reorientation experts trained beforehand with a
fixed wrist. They are frozen and wrapped: a scripted wrist move brings the
hand to their training pose, and their own success predicate ends the stage.

\subsection{Distilling the Regrasp into a VLA}
\label{sec:vla}
\paragraph{Data.}\label{sec:data} The two regrasp experts are rolled out from
randomized starts with the tool in the hand and the wrist fixed, over four
start grasps and two instructions per tool. In two of these eight cells the
start grasp already suits the instruction, and the expert keeps it. Each
episode stores, at 50~Hz, the two views, proprioception, touch, the finger
command, and an assessment of the grasp that is written from the simulator
state: tool orientation, grasp location, required grasp, and next motion.

\paragraph{Backbone.} The student is FTP-1~\cite{yuan2026ftp1}, a tactile VLA
in the $\pi_0$ family~\cite{pi0}: a PaliGemma vision-language backbone, a
flow-matching~\cite{lipman2023flow} action expert, and a tactile expert. It
predicts 32-step action chunks (0.64~s) with 10 denoising steps. We do not
change the architecture.

\paragraph{Inputs.} The prompt holds the instruction.
The images are the third-person and the wrist view at $224\times224$ (the
supplement gives the camera placement). Proprioception is
the 20 finger joints and the wrist pose. Touch is the three-axis force on each
of the five fingertip pads ($5\times3$) and an effort proxy for the four
joints of each finger, the commanded minus the measured position
($5\times4$).

\paragraph{Assess, then act.} The VLA first states the assessment as text and
then predicts the action chunk, so a wrong judgment and a wrong motion can be
told apart. The actions are trained with the flow-matching objective on the
experts' finger commands. Tool identity enters only through the instruction.

\paragraph{Relation to the planner.} The planner and the VLA both judge the
grasp from the same two views. In Sec.~\ref{sec:exp-main} either the
planner's decision gates a teacher's regrasp, or the VLA takes the whole
step.

\section{Experiments}
\label{sec:exp}

The experiments ask whether the judge-and-regrasp step is worth having and
what each part of it contributes. \textbf{Q1}: a teacher has brought the tool
into the hand; does judging the grasp and regrasping when needed raise the
success of the use that follows, against using the tool directly and against
always regrasping? \textbf{Q2}: what makes the judgment work? \textbf{Q3}:
can a VLA carry out the regrasp, and where does it lose against its expert?
Section~\ref{sec:exp-teachers} reports the teachers that pick and use the
tools.

\begin{figure}[t]
  \centering
  \includegraphics[width=\columnwidth]{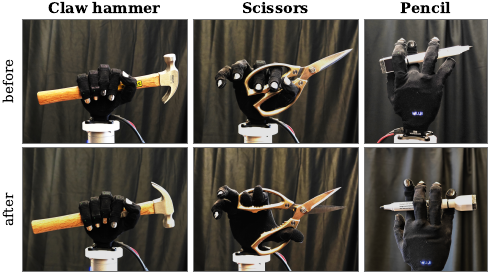}
  \caption{\textbf{Grasps before and after the in-hand regrasp}, on the
  physical hand that the simulation models: the hammer turned by half a turn
  about its handle, the scissors opened, and the pencil flipped end over end.
  All experiments are in simulation.}
  \label{fig:real}
\end{figure}

\paragraph{Simulation.} All experiments run in MuJoCo~\cite{mujoco} with 5~ms
physics steps and 50~Hz control. The robot is a Wuji Hand~2 model with 20
active DoF on a free 6-DoF wrist; Fig.~\ref{fig:real} shows the grasps
before and after each regrasp on the physical hand. The scissors stages are trained in a copy
of the scene with merged collision geometry, partly on a GPU port of the
simulator. Every reported number comes from the original scenes, with
deterministic actions and one run per start. Training details are in the
supplement.

\begin{table*}[t]
\centering
\footnotesize
\setlength{\tabcolsep}{2.6pt}
\newcommand{\ci}[1]{\,{\scriptsize(#1)}}
\begin{tabular}{@{}l ccl ccccl ccl@{}}
\toprule
 & \multicolumn{3}{c}{Hammer (strike grasp)} & \multicolumn{5}{c}{Pencil} & \multicolumn{3}{c}{Scissors}\\
\cmidrule(lr){2-4}\cmidrule(lr){5-9}\cmidrule(l){10-12}
 & drive & pull & all & T, write & T, erase & E, erase & E, write & all & closed & open & all\\
Starts & 296 & 298 & 594 & 172 & 172 & 177 & 177 & 698 & 50 & 37 & 87\\
\midrule
Use directly (no regrasp step) & 99.7 & 1.0 & 50.2\ci{46.2--54.2} & 97.7 & 0.0 & 89.3 & 0.0 & 46.7\ci{43.0--50.4} & 92.0 & 97.3 & 94.3\ci{87.2--97.5}\\
Always regrasp & 0.0 & 99.7 & 50.0\ci{46.0--54.0} & 0.0 & 85.5 & 0.0 & 91.5 & 44.3\ci{40.6--48.0} & \textbf{100} & 97.3 & \textbf{98.9}\ci{93.8--99.8}\\
Planner, third view $\to$ teacher regrasp & 99.7 & 99.7 & 99.7\ci{98.8--99.9} & 68.0 & 20.9 & 54.2 & 28.2 & 42.8\ci{39.2--46.5} & 98.0 & 97.3 & 97.7\ci{92.0--99.4}\\
Planner, two views $\to$ teacher regrasp & \textbf{99.7} & \textbf{99.7} & \textbf{99.7}\ci{98.8--99.9} & \textbf{97.1} & \textbf{83.7} & \textbf{87.0} & \textbf{91.0} & \textbf{89.7}\ci{87.2--91.7} & 98.0 & 97.3 & 97.7\ci{92.0--99.4}\\
VLA judges and regrasps & 95.6$^{\dagger}$ & 98.3 & 97.0$^{\dagger}$\ci{95.3--98.1} & 98.3 & 70.9 & 85.3 & 49.7 & 75.9\ci{72.6--79.0} & -- & -- & --\\
\midrule
Oracle decision $\to$ teacher regrasp & 99.7 & 99.7 & 99.7\ci{98.8--99.9} & 97.7 & 85.5 & 89.3 & 91.5 & 91.0\ci{88.6--92.9} & 100 & 97.3 & 98.9\ci{93.8--99.8}\\
\bottomrule
\end{tabular}
\caption{\textbf{Success of the use that follows (\%).} A teacher delivers the
grasp; the method decides whether to regrasp (rotate the hammer, flip the
pencil, open the jaw); teachers execute the regrasp and the use, except in
the VLA row, where the VLA decides and regrasps and a teacher executes the
use. T and E: pencil tip or eraser forward. All starts are test starts
held out from the teachers and from the planner's training data, except that
the pencil flip expert was trained on the whole grasp library (supplement).
One run per start; parentheses give Wilson 95\% intervals. $^{\dagger}$The VLA acts at the regrasp pose (298 starts per use); for
driving, the strike is taken from the pick of the same start.}
\label{tab:main}
\end{table*}

\subsection{Does the Regrasp Step Help? (Q1)}
\label{sec:exp-main}
\paragraph{Setup.} A teacher brings the tool into the hand, and the
instruction names the use: drive or pull the nail, write or erase, cut the
rope. A method then hands the state to the teacher of the use, or first runs
the regrasp. We score the functional predicate of the instructed use
(Sec.~\ref{sec:problem}). The hammer starts are the states at which the gated
pick hands over (296 for driving, 298 for pulling), all in the strike grasp;
the pencil starts are held grasps with the tip (172) or the eraser (177)
forward; the scissors starts are lifted scissors whose jaw a fixture has
closed (50) or left open (37). For the pencil and the scissors we keep only
starts whose source the planner never saw in training.

\begin{figure}[t]
  \centering
  \includegraphics[width=\columnwidth]{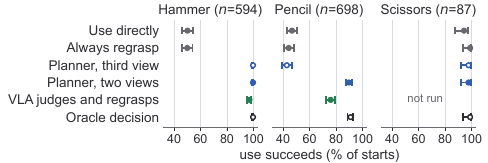}
  \caption{\textbf{Use success with Wilson 95\% intervals} (the ``all''
  columns of Table~\ref{tab:main}). With the two-view planner the interval
  overlaps that of the oracle decision; on the scissors all intervals overlap.}
  \label{fig:result}
\end{figure}

\paragraph{Results.} Table~\ref{tab:main} and Fig.~\ref{fig:result} give the
outcome. Used directly,
the delivered grasp works when it happens to fit the instruction and fails
when it does not: prying in the strike grasp succeeds from 3 of 298 starts,
and erasing with the tip or writing with the eraser from none of 349. Always
regrasping fails the other half for the same reason. With the two-view
planner deciding, the use succeeds from 99.7\% of the hammer starts and
89.7\% of the pencil starts, 49.5 and 43.0 points above direct use; this
equals an oracle decision for the hammer and is 1.3 points below it for the
pencil. Without the wrist view the pencil falls to 42.8\%, below direct use,
because the planner then misreads which end of the pencil is forward. The
hammer does not fall (99.7\%): at the pick its grasp is always the strike
grasp, so the decision follows from the instruction alone, and the wrist view
matters only where the grip is fine.

When the VLA of Sec.~\ref{sec:exp-regrasp} takes the step in place of
planner and teacher, judging and regrasping by itself, the use succeeds
from 97.0\% of the hammer starts and 75.9\% of the pencil starts, the latter
29.2 points above direct use (95\% interval 25.5--33.0). Its loss against the
teacher is in the flip, where it drops the pencil in up to 39\% of the episodes.

Scissors behave differently. Opening is necessary: with the jaw locked at
its closed angle, the rope is cut from none of 95 closed test starts. But
when the closed scissors are used directly, the align teacher opens the jaw
by itself (in every closed start, after a median of 8 ticks), so direct use
already reaches 94.3\%. Checking the jaw and opening it when it is closed
gives 97.7\%, and always opening, which costs five ticks on an open jaw and
does no harm, equals the oracle (98.9\%). On an episode family that the
teachers never saw, always opening raises success from 70.5\% (43/61) to
96.7\% (59/61). A decision is needed when a wrong regrasp makes
the use impossible, as for the hammer and the pencil.

The hammer rows differ in where the decision is taken. The strike teacher
starts only from the state at the pick (from the regrasp pose it never
succeeds, 0/298), so the planner is asked at the pick and its rollouts are
continuous. The VLA works at the regrasp pose; its drive entry counts a
start when it keeps the strike grasp there and the strike succeeds from the
pick of that start. At the pick the hammer is always in the strike grasp, so
the hammer tests whether the planner connects the instruction to the grasp
it sees; differing grasps are tested by the pencil and in
Sec.~\ref{sec:exp-planner}.

\begin{table}[t]
\centering
\footnotesize
\setlength{\tabcolsep}{3.4pt}
\begin{tabular}{@{}lccccccc@{}}
\toprule
 & & & \multicolumn{3}{c}{Explicit} & \multicolumn{2}{c}{Conditional}\\
\cmidrule(lr){4-6}\cmidrule(l){7-8}
 & All & CF & Pen. & Ham. & Sci. & Pen. & Ham.\\
\midrule
Majority & 35.0 & 0.0 & -- & -- & -- & -- & --\\
Third view & 63.7 & 36.7 & 53.4 & 75.7 & 72.9 & 53.9 & \textbf{60.0}\\
Third + wrist & \textbf{81.2} & \textbf{66.1} & \textbf{94.2} & \textbf{86.6} & \textbf{82.3} & \textbf{85.3} & 58.3\\
\bottomrule
\end{tabular}
\caption{\textbf{Planner accuracy on its test set (\%)}, evaluated once
after checkpoint selection on validation. \emph{All}:
next subtask over 11,858 questions. \emph{CF}: counterfactual pairs, both
answers right (2,963 pairs). The other columns are the first choice after the
pick. \emph{Explicit}: the instruction names the use, so the answer depends
on the grasp (1,194 pencil, 522 hammer, and 1,262 scissors questions).
\emph{Conditional}: the instruction depends on the board or the nail (3,280
and 1,229).}
\label{tab:vlm}
\end{table}

\subsection{What Makes the Judgment Work (Q2)}
\label{sec:exp-planner}
\paragraph{A fixed policy is not enough.} On the planner's test set
(Table~\ref{tab:vlm}), over the 9,775 first choices after
the pick, a policy that always keeps the grasp can be right in at most
40.4\% and one that always changes it in at most 48.0\%; the planner is right
in 78.0\%. On counterfactual pairs the two fixed policies score 0 and at most
8.5\%, the planner 66.1\%.

\paragraph{The wrist view.} The same model trained without the wrist view
loses 17.5 points of next-subtask accuracy (95\% interval 16.5--18.4) and
29.4 points on pairs (27.3--31.7). The loss is where the grasp decides: with
an explicit instruction the pencil choice falls from 94.2\% to 53.4\% and the
hammer choice from 86.6\% to 75.7\%.

\paragraph{Grasp against scene.} The planner reads the grasp better than the
scene. When the hammer instruction depends on whether the nail is driven in,
it is right in 58.3\% with the wrist view and 60.0\% without: the nail state
is read correctly in 65.2\% of the answers, the hammer grasp in 89.9\%.
Errors follow the state that is read: over all tools the subtask is right in
90.7\% of the answers whose decisive state key is right and in 12.4\% of the
others, and the wrist view raises the pencil grip key from 58.2\% to 94.5\%.

\paragraph{Fine-tuning.} A general-purpose multimodal model
(\texttt{gpt-6.1-sol}, zero-shot), given the same two images, the
instruction, and a definition of every subtask, answers 28.9\% of 1,790
sampled test questions and 5.3\% of 619 pairs; the planner answers 77.1\%
and 61.9\% of the same ones.

\paragraph{Stating the grasp first.} A planner trained to answer with the
next subtask alone, without first stating the state and whether the grasp
affords the use (same data and number of training samples), loses 4.3 points
of next-subtask accuracy (3.6--5.1) and 13.0 points on counterfactual pairs.

\paragraph{States that teachers deliver.} The planner of Table~\ref{tab:vlm}
was trained on library grasps. On states that teachers deliver it fails at
first: at the hammer pick, where the hand is still at the rack, it reads the
strike grasp in 5 of 594 states, and the use succeeds from 49.3\% of the
starts, no better than a fixed policy. Trained for 2,500 more steps on
states from other teacher starts, and with answers that state only the grasp
when the instruction is explicit, it decides correctly at all 594 picks. At
the regrasp pose, where the teachers deliver both the strike and the claw
grasp, it then chooses correctly in 91.3\% to 100\% of the four combinations
of grasp and use (41.3\% to 97.0\% before), and its accuracy on the
unchanged test questions stays at 83.1\%.

\subsection{Regrasp by a VLA (Q3)}
\label{sec:exp-regrasp}
\begin{table}[t]
\centering
\footnotesize
\setlength{\tabcolsep}{2.2pt}
\begin{tabular}{@{}lccc@{}}
\toprule
Method & Succ. (\%) & 95\% int. & Drift (cm)\\
\midrule
\multicolumn{4}{@{}l}{\emph{(a) Pencil, single-tool model, two passes ($n{=}480$)}}\\
Expert, privileged pose & 81.5 & 78--85 & 0.48\\
Distilled VLA, end to end & 76.5 & 72--80 & 3.34\\
\quad given the true assessment$^{a}$ & 80.0 & 74--85 & 3.39\\
\quad assessment hidden from actions & 75.6 & 72--79 & 3.13\\
\quad no stated assessment & 77.1 & 73--81 & 3.05\\
\quad no touch & 77.3 & 73--81 & 3.20\\
VLA assessment, expert actions & 80.2 & 76--84 & 0.50\\
\quad pose estimated from images & 82.1 & 78--85 & 0.48\\
\midrule
\multicolumn{4}{@{}l}{\emph{(b) One model, pencil and hammer, one pass ($n{=}240$)}}\\
Hammer (expert: 91.0)$^{b}$ & 94.2 & 90.4--96.5 & --\\
Pencil & 66.3 & 60.1--71.9 & --\\
\bottomrule
\end{tabular}
\caption{\textbf{Distilling the in-hand regrasp.} Fixed wrist, tool already
in hand; success over all eight cells of a tool (four start grasps, two
instructions, 30 starts per cell). \emph{Drift} is the displacement of the
pencil in the two cells where the grasp should be kept. The two passes in (a)
share their starts, so those intervals are optimistic. $^{a}$One pass
($n=240$). $^{b}$The hammer expert reaches 90.8\% and 91.2\% in two passes of
the same evaluation.}
\label{tab:vla}
\end{table}

\paragraph{Setup.} The VLA is evaluated on the regrasp alone
(Sec.~\ref{sec:vla}): fixed wrist, tool already in hand, eight cells per tool
(four start grasps, two instructions), success when the grasp that the
instruction requires has held for 0.5~s. It is trained on 9,400 expert
episodes per tool and has no separate planner; the supplement gives the
protocol.

\paragraph{Results.} End to end, the pencil VLA reaches 76.5\% against
81.5\% for its privileged expert (Table~\ref{tab:vla}); on the four cells
that need a regrasp the gap is 10.1 points ($p=0.006$). The assessment is not
the bottleneck. At the start of an episode all four stated fields are right
in 91.7\% of the pencil and 95.4\% of the hammer episodes, and the required
grasp is never misjudged for the pencil. Giving the VLA the true assessment
adds 3.4 points ($p=0.54$), and its own assessment with the expert's actions
reaches 80.2\%. The loss is in the actions: where the grasp should be kept,
the pencil drifts by 3.34~cm against 0.48~cm under the expert. Removing touch
changes success by less than one point. One model for both tools reaches
94.2\% on the hammer, level with its expert (91.0\%), and 66.3\% on the
pencil, 10.2 points below the single-tool model.

\paragraph{From teacher-delivered grasps.} The starts above are library
grasps. On the hammer states that the teachers deliver (298 in the strike
grasp, 297 in the claw grasp), the two-tool model regrasps to the claw grasp
from 69.5\% of the strike grasps and keeps the strike grasp, when told to
drive, in 58.1\%, against 94.0\% and 96.6\% for the expert. We continue its
training for 6,000 steps on 5,973 expert episodes that start from
teacher-delivered states of other starts, mixed with the original data. It
then regrasps from 99.0\% and keeps the grasp in 97.3\% of the strike
grasps, and handles both instructions from all 297 claw grasps; on the
library-grasp benchmark it stays at 95.0\% (hammer) and 72.1\% (pencil).
With instruction phrasings that were held out from training, the four
cases stay at 98.3\% to 100\%. Handed back to the pry teacher, the nail is
pulled from 293 of the 298 starts (98.3\%; 68.5\% before the further
training, 96.3\% with the expert's regrasp), against 3 without the step
(Table~\ref{tab:main}).
\begin{table*}[t]
\centering
\footnotesize
\setlength{\tabcolsep}{6pt}
\begin{tabular}{@{}llcccc@{}}
\toprule
Tool & Chain or segment & Success (\%) & Count & 95\% interval & Handover (ticks)\\
\midrule
\multirow{3}{*}{Scissors}
 & Full chain: reach$\to$lift$\to$move$\to$align$\to$cut & 87.7 & 50/57 & 76.8--93.9 & 38\\
 & \quad on an unseen episode family & 80.6 & 29/36 & 65.0--90.2 & --\\
 & \quad on displaced placements$^{a}$ & 68.0 & 87/128 & 59.5--75.4 & --\\
\midrule
\multirow{3}{*}{Hammer}
 & Pick$\to$align$\to$strike & 97.7 & 293/300 & 95.3--98.9 & 36, 28\\
 & Pick$\to$regrasp$\to$pry & 99.0 & 297/300 & 97.1--99.7 & 39\\
 & \quad on displaced placements & 97.7 & 125/128 & 93.3--99.2 & --\\
\midrule
\multirow{6}{*}{Pencil}
 & Write, as the last stage & 98.0 & 842/859 & 96.9--98.8 & --\\
 & Write$\to$flip & 96.4 & 828/859 & 94.9--97.4 & 46\\
 & Erase, as the last stage & 90.0 & 748/831 & 87.8--91.9 & --\\
 & Erase$\to$flip$\to$write & 63.5 & 528/831 & 60.2--66.7 & 179\\
 & Flip, write to erase / erase to write$^{b}$ & 89.1 / 92.0 & 49/55, 138/150 & 78.2--94.9, 86.5--95.4 & --\\
 & Full sequence from the holder, four conditions$^{c}$ & 0.0 & 0/512 & -- & --\\
\bottomrule
\end{tabular}
\caption{\textbf{Teacher chains.} Success from test starts, held out except
in the rows marked $^{b}$ and $^{c}$; one deterministic run per start, with
Wilson 95\% intervals. Handover is the median tick at which a learned
handover fires (50~Hz), in chain order.
$^{a}$Holder and rope posts displaced independently by up to 3~cm, one run per
layout; this row uses the other of the two tied first-stage checkpoints.
$^{b}$On library grasps that the flip expert saw in training.
$^{c}$Validation starts, with the real stages after the pick.}
\label{tab:teachers}
\end{table*}

\subsection{Teachers}
\label{sec:exp-teachers}
Table~\ref{tab:teachers} reports the teacher chains that deliver the grasps
and execute the uses, from held-out starts (Sec.~\ref{sec:protocol}). The
scissors chain cuts the rope from 87.7\% of its starts; giving the initial
state directly to the lift stage never succeeds (0/57), so the learned first
handover is needed. The hammer chains reach 97.7\% (strike) and 99.0\% (pry,
which contains the regrasp). With the pencil in hand, writing
succeeds from 98.0\% and erasing from 90.0\% of the starts. No teacher picks
the pencil from its holder in a grasp that the flip can use (0/512), so the
pencil experiments start from a held pencil.

\section{Analysis and Limitations}
\label{sec:analysis}

\paragraph{A handover works if the next stage can finish from it.} Handover
states often lie outside the next stage's training distribution and still
work: in the hammer chain, align hands over with the hammer moving at
0.73~m/s, outside the central 95\% of the strike stage's training starts,
and strike finishes from 293 of 296. The reverse also holds. The pencil pick
hands over states that pass the flip expert's start check in 251 of 253
cases, and the flip finishes from none: the pick clamps the pencil against
the palm, and the flip needs a fingertip grasp. Downstream success, which
backward chaining trains on and which Table~\ref{tab:main} measures, is the
test that matters.

\paragraph{One VLA for the whole task fails.} Before narrowing the model to
one step, we trained a single VLA on full-task rollouts of the three tools,
from the holder to the use (594 successful episodes of privileged
controllers; supplement). From 48 held-out starts per tool it lifts the tool
in a stable grasp from 31, 47, and 43 (pencil, hammer, scissors) and
completes the task from 0, 0, and 8. Replaying a controller up to one segment
and then handing control to the VLA locates the failures. The uses fail even
from the controller's states: the first write or erase (0/16), the write
after a flip (0/33), the hammer strike (0/32), and the pull (0/23). The
regrasp is learned in one case and lost at the handover: the pencil flip
before writing succeeds from 36 of 36 starts after the controller's pick and
in 5 of 11 after the VLA's own pick, and the hammer rotation fails from the
controller's state as well (0/32; the hammer is dropped). Each segment needs
contact-rich precision, the errors of one segment become the start states of
the next, and 78 to 309 demonstrations per tool do not cover them. This is
why REUSE asks the model for the one step that needs a judgment and leaves
the pick and the use to teachers.

\paragraph{Limitations.} All results are from simulation. The model is asked
for one step; picks and uses are executed by teachers, which reuse two
reorientation experts and start states from scripted controllers. The grasp
labels are simulator predicates, not the outcome of trying the use. The
planner reads scene state (the nail) poorly, and its decision is not needed
for scissors. No teacher picks the pencil from its holder, the closed
scissors jaws come from a fixture, and the hammer's strike teacher starts
only from the state at the pick.

\section{Conclusion}
\label{sec:conclusion}

We studied task-conditioned in-hand regrasping: judging whether the grasp in
the hand affords the instructed use, and changing it in hand when it does
not. From grasps that teachers deliver, this one step raises the success of
the use from about one half to 99.7\% for a claw hammer and 89.7\% for a
pencil, at or close to an oracle decision; for scissors the regrasp is
harmless and can always be run. A VLA that takes the whole step by itself
reaches 97.0\% and 75.9\%, and loses against the teacher in the motion, not
in the judgment. The next steps are to make the VLA's pencil flip as
reliable as its hammer regrasp, to extend it to the pick and the use, and to
transfer the step to the physical hand.

\section*{LLM Usage Statement}

The authors used LLM-based assistants (including Claude, Anthropic) in
preparing this work: to draft and edit the text and \LaTeX{} of this manuscript
from the authors' experiment records, to help search and organize related
work, to help write and run experiment, analysis, and figure scripts under the
authors' direction, and to obtain reviewer-style feedback on the draft. Every reported number comes from the
simulation runs recorded in the authors' experiment log; no number was
generated by a language model. The authors reviewed the manuscript and take
full responsibility for its content.

{
    \small
    \bibliographystyle{ieeenat_fullname}
    \bibliography{main}
}

\end{document}